\documentclass[sigconf,nonacm]{acmart}
\setcopyright{none}
\AtBeginDocument{%
  }

\acmConference[AI in Healthcare Course Report]{AI in Healthcare Course Report}{2026}{UT Austin}

\begin{document}

\title{Evidence-Grounded OTC Medication Identification with Compact Models and a Large Language Model}

\author{Jibin Joseph}
\affiliation{%
  \department{Department of Computer Science}
  \institution{The University of Texas at Austin}
  \city{Austin}
  \state{Texas}
  \country{USA}}
\email{jibinjoseph@utexas.edu}
\renewcommand{\shortauthors}{Joseph}

\begin{abstract}
An over the counter medicine name may refer to several products with different active ingredients. Identifying the correct formulation therefore requires both matching product details and recognizing when the available evidence is insufficient. This study compares XGBoost, a hybrid Set Transformer with 881,513 trainable parameters, an untuned Gemma 4 31B model, and a deterministic FDA and RxNorm resolver. A source grounded benchmark was constructed from official drug listings and labels. The comparison uses 230 selected validation cases across 153 medication family groups. Joint accuracy was 79.57\% for XGBoost, 83.91\% for the Set Transformer pipeline, and 84.35\% for Gemma. Gemma was substantially better at ingredient and formulation identification. The compact systems correctly abstained on all 22 designated ambiguous requests after deterministic verification, but also withheld answers unnecessarily. Verification increased the hybrid pipeline's joint accuracy by 9.13 percentage points. The results suggest that compact, evidence-grounded systems can approach the overall score of a larger language model on a constrained task, although their final reliability depends strongly on rules applied after learned prediction.
\end{abstract}


\maketitle

\section{Introduction}
\label{sec:intro}

A medicine name does not always identify a unique product. Over the counter (OTC) medicines may share a brand name while differing in active ingredients, strength, or dosage form. Even a minor difference between product descriptions can change the correct ingredient list. For instance, two product records called PROINNATE Numbing Cream contain menthol alone and lidocaine together with menthol, respectively \cite{hrp_proinnate_menthol,hrp_proinnate_combo}. A system given only the displayed name cannot determine which formulation is intended. This example illustrates ambiguity in product records, not an observed medication error. The World Health Organization treats look alike and sound alike medicine confusion as a medication safety concern \cite{hrp_who_lasa}. Experimental work has also linked drug name confusability to observed pharmacy errors \cite{hrp_lambert2025}.

A drug lookup can return ingredients with high accuracy when an exact product identifier is supplied. The problem becomes harder when an identifier is missing or several matching products remain. A language model may extract a correct ingredient list from a label but choose the wrong label for the request. A smaller model may make a useful prediction from structured candidate records, yet still require rules to prevent unsupported claims. It is therefore important to evaluate complete responses rather than a single classification score.

This study asks three questions. \textbf{RQ1} examines how accurately different AI approaches identify OTC medicines and active ingredients. \textbf{RQ2} asks how the approaches handle similar names and incomplete information. \textbf{RQ3} examines the trade offs between accuracy, evidence verification, and computational efficiency. The comparison covers an XGBoost classifier, a compact hybrid Set Transformer, an untuned Gemma 4 31B model, and a deterministic source resolver.

The benchmark includes formulation conflicts, same ingredient controls, and ambiguous descriptions. The evaluation distinguishes predictions made by the compact models from final decisions enforced by the evidence adapter. This separation helps identify the contributions of the learned models and rule based verification.

\section{Related Work}
\label{sec:related}

\subsection{Medication matching and drug information}

RxNorm provides standard drug concepts and relationships that help compare medication descriptions and ingredients \cite{hrp_nelson2011}. However, matching a name to a standardized ingredient is not always equivalent to identifying a particular retail formulation. RxMap combines RxNorm candidate generation with language model parsing and ingredient level reconciliation \cite{hrp_rxmap2026}. RxEmbed studies medication mapping with learned representations and automated review of the mappings \cite{hrp_rxembed2025}. These methods establish the usefulness of combining terminology with learned prediction. The present task differs by asking which product details the supplied evidence can justify, including when no unique formulation can be selected.

Gisladottir et al. evaluated language models for extracting safety information from prescription drug labels \cite{hrp_gisladottir2026}. Drug label extraction is closely related to this study because both use structured fields and natural language descriptions. Yet a correctly extracted field can still be attributed to the wrong product if several labels have similar names. Both selection and factual support must therefore be checked.

\subsection{Set models and selective prediction}

The Set Transformer models interactions among unordered inputs using attention \cite{hrp_settransformer2019}. This is relevant when a medicine description retrieves a variable number of possible product records. The order of returned candidates should not determine the medicine's ingredients. A second relevant idea is selective prediction, in which a model can decline to answer when a prediction is unreliable \cite{hrp_selectivenet2019}. For medication identification, abstention can also be required by the evidence itself. If two plausible formulations remain, confident ranking of one candidate is not enough to justify a unique answer. A useful system must balance appropriate abstention against refusing requests that already contain sufficient information.

\section{Data and Benchmark}
\label{sec:data}

\subsection{Source records and preparation}

The dataset combines the FDA National Drug Code (NDC) Directory, FDA Structured Product Labeling through drug label archives, and the November 2026 RxNorm release \cite{hrp_fda_ndc,hrp_fda_label,hrp_nlm_rxnorm}. The FDA records supply displayed names, product identifiers, dosage forms, strengths, routes, and ingredient descriptions. RxNorm provides normalized ingredient identities. Source versions and record identifiers were retained to connect a final answer to its underlying evidence.

\begin{figure}[t]
\centering
\includegraphics[width=\columnwidth]{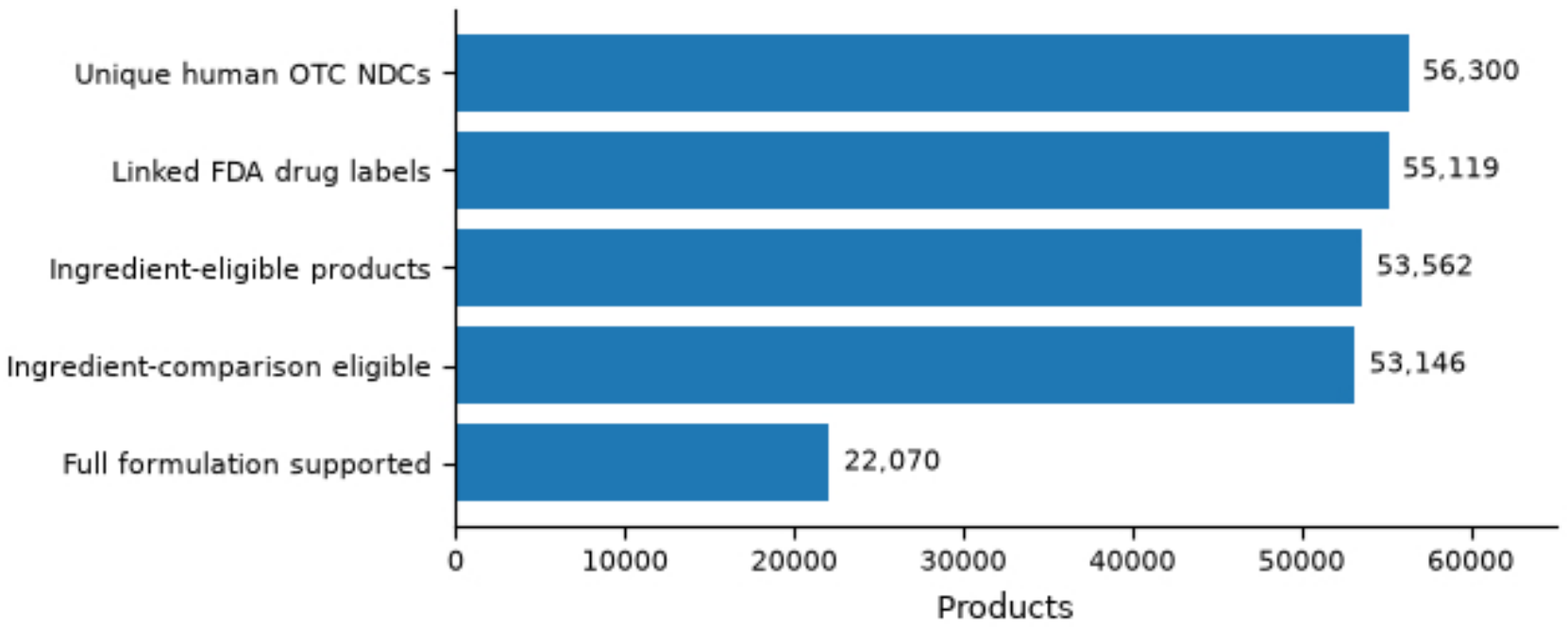}
\Description{Horizontal bars indicating product counts at source data eligibility stages, from unique OTC NDC records to complete supported formulations.}
\caption{Source data coverage for eligible OTC records. The smaller formulation set reflects stronger evidence requirements for strength, form, and route.}
\label{fig:source}
\end{figure}

The acquisition contained 138,333 NDC records and 264,736 drug label records. After selecting human OTC products and reconciling repeated records, 56,300 unique NDCs remained. The final source summary recorded 55,119 products with linked label records and 53,562 ingredient eligible products. Of these, 53,146 were eligible for ingredient comparison, while 22,070 had sufficiently complete information for the supported formulation level checks. These counts measure different evidence requirements and should not be interpreted as successive estimates of clinical correctness. Figure~\ref{fig:source} summarizes the source eligibility stages.

Original ingredient names were kept beside normalized identities. Different salts or strengths were not silently treated as identical ingredients or formulations. Missing source fields were preserved as unknown rather than interpreted as evidence of absence. The FDA notes that NDC listings contain labeler submitted information and do not establish that a product has been independently verified or approved by the agency \cite{hrp_fda_ndc}.

\subsection{Benchmark construction and splits}

The source records were used to construct three linked tasks. A product request asks for a supported identifier, ingredient set, or formulation. A two product request asks whether ingredient sets agree and which exact active ingredients overlap. An ambiguous request tests whether the system withholds a unique selection when several source supported possibilities remain. Candidate discovery included 221 identical name groups with differing normalized ingredient sets, 673 near name conflict pairs, and 2,308 same ingredient control candidates. These were screening results rather than independently verified benchmark counts.

The complete prepared benchmark contained 145,401 cases, divided by conservative medication family groups into 81,251 training, 15,393 validation, and 48,757 sealed test cases. Related products and derived pairs were kept together to reduce overlap between partitions. A further challenge isolation check quarantined 5,879 training cases, leaving 75,372 approved examples. After challenge related families were excluded, 12,354 validation cases remained for development. These were divided into 9,002 early stopping cases and 3,352 calibration cases. The original sealed test partition remained unused in this report.

\subsection{The focused challenge}

The final comparison uses a fixed 230 case challenge drawn from the validation partition. The cases cover 153 conservative medication family groups and five complementary evaluation roles, summarized in Table~\ref{tab:challenge}. The roles test different mistakes rather than reflect the frequency of these problems in ordinary OTC use. For example, similar name conflicts test incorrect formulation selection, while same ingredient controls test false differences. Ambiguity cases require a justified refusal. The challenge contains 201 ingredient comparisons, 24 ambiguity detection tasks, and five product identification tasks. Task types and scoring roles are separate classifications, so their counts should not be added to the rows in Table~\ref{tab:challenge}.

\begin{table}[t]
\caption{Composition of the fixed 230 case challenge. Categories are evaluation roles and not population level prevalence estimates.}
\label{tab:challenge}
\centering
\begin{tabular}{@{}p{0.76\columnwidth}r@{}}
\toprule
Challenge category & Cases \\
\midrule
Different ingredient formulations, no NDC & 34 \\
Different ingredient formulations, with NDC & 86 \\
Same ingredient controls & 80 \\
Ambiguous descriptions & 22 \\
Supplementary source checks & 8 \\
\midrule
Total & \textbf{230} \\
\bottomrule
\end{tabular}
\end{table}

The evidence available within each category matters. The 34 cases without explicit NDCs contain 68 product requests, of which 65 have a single retrieved candidate. Many also provide strength, route, or dosage form. They are therefore not equivalent to unresolved name only inputs. In contrast, the 22 designated ambiguity cases are name only requests with multiple candidate formulations. The study also contains 113 sunscreen or topical cases, so the selected challenge does not represent the complete OTC market.

All 230 challenge cases underwent source-based review under the project evidence policy. 35 were linked to an earlier accepted review sample and 195 to subsequent source checks. These are not independent clinical adjudications. In addition, the cases were selected from validation data and their categories were available during the research process. They do not constitute a completely unseen external test. No model tuning was performed using their final reference answers in the frozen compact model comparison.

\section{Methods}
\label{sec:methods}

\subsection{Task and workflow}

Each request contains a medicine name and any available identifier, strength, form, or route. The retrieval stage returns structured candidate product records with source provenance. A model then assesses how far that evidence supports the requested product. The structured response can identify an exact NDC, a shared formulation, an ingredient set, insufficient information, no match, or a source conflict. An exact NDC is not required when several legitimate codes describe the same supported formulation.

\begin{figure*}[t]
\centering
\includegraphics[width=0.96\textwidth]{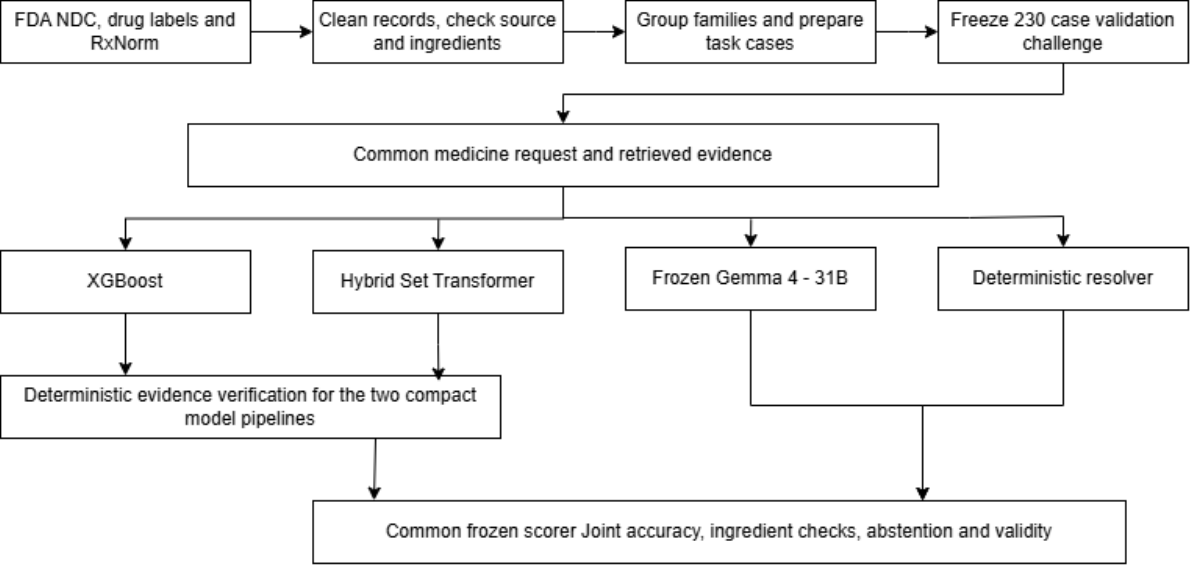}
\Description{Flowchart from FDA and RxNorm source preparation through fixed challenge cases, four comparison approaches, deterministic verification for compact models, and common evaluation.}
\caption{The research workflow. The two compact model pipelines use a deterministic verification stage before common scoring. Gemma and the source resolver are evaluated using the same frozen response contract and reference cases.}
\label{fig:workflow}
\end{figure*}

For two supported ingredient sets $I_a$ and $I_b$, ingredient overlap is defined as $I_a\cap I_b$. A shared ingredient is a descriptive finding, not evidence of a harmful combination or a drug interaction. Figure~\ref{fig:workflow} shows the source preparation, common candidate evidence, four approaches, and final scoring procedure.

\subsection{XGBoost}

XGBoost provides a strong comparison for structured candidate information \cite{hrp_xgboost2016}. Its features describe name similarity, character trigrams, NDC matches, agreement in strength and dosage form, source coverage, and missing query fields. Request level summaries describe the number of candidates and variation in their ingredients and formulations. Separate classifiers predict candidate support, identification status, evidence sufficiency, and formulation support. The project compared tree depths four and six, selected depth six on development status loss, and calibrated the output thresholds on a separate development partition. The resulting saved models occupied 10.79 MB.

\subsection{Hybrid Set Transformer}

The hybrid neural architecture uses a query and the retrieved candidate set as separate inputs. Five query text fields are represented using a byte level character CNN and field embeddings, together with five missing field indicators. Each candidate contributes six text fields and nine structured or missingness flags. A second character CNN encodes candidate text. Candidate representations attend to the query fields through cross attention, then pass through two masked self attention blocks with four heads each. Query conditioned attention pooling summarizes the set, including information about the number of real candidates. A candidate level head predicts source support, while three request level heads predict identification status, sufficiency, and formulation support.

\begin{figure*}[t]
\centering
\includegraphics[width=0.96\textwidth]{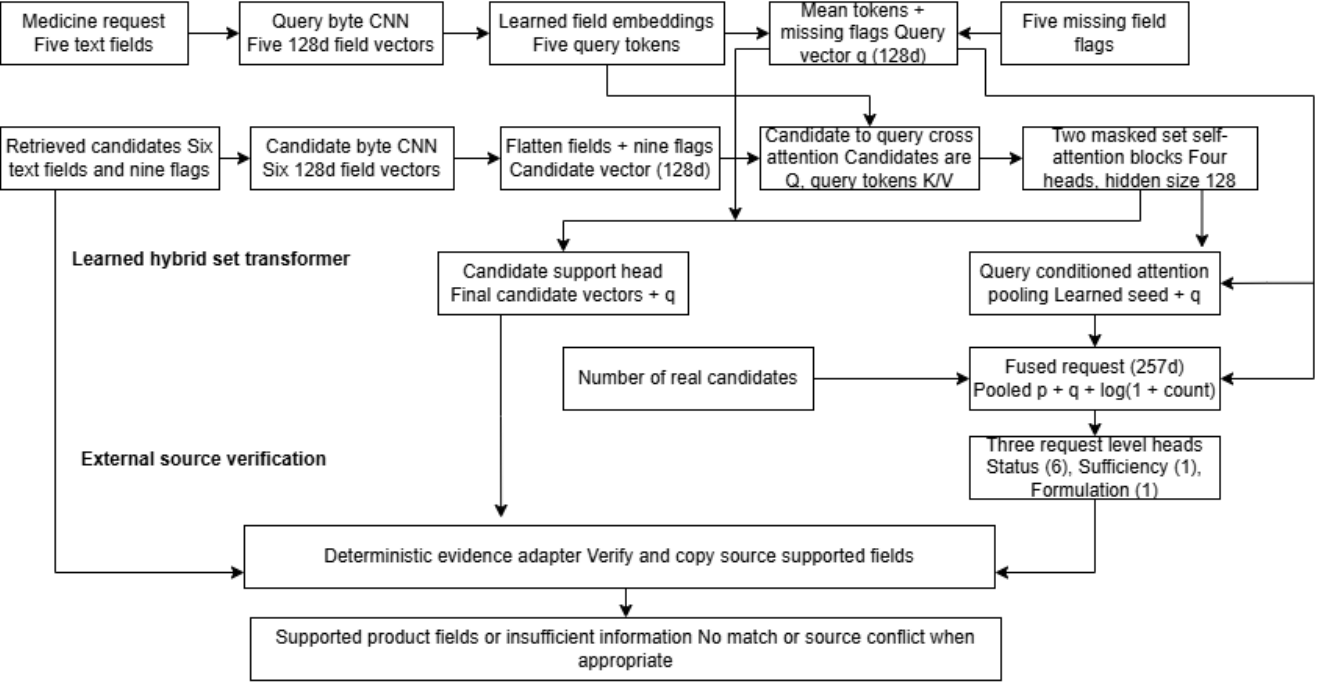}
\Description{Architecture diagram showing query and candidate character CNN encoders, cross attention, masked set attention, query conditioned pooling, four prediction heads, and the separate evidence adapter.}
\caption{Hybrid Set Transformer for evidence-grounded OTC medicine identification. Separate byte level CNN encoders represent the request and retrieved product records. Candidate to query cross attention and masked self attention model the candidate set. A query conditioned pooled representation and the final candidate representations feed four prediction heads. An external deterministic adapter verifies the evidence and assembles supported product and ingredient information.}
\label{fig:architecture}
\end{figure*}

The network has 881,513 trainable parameters with a hidden width of 128. Candidate order is not used as positional information, and padding masks prevent artificial records from entering the attention calculation. The network is a project specific, query conditioned architecture motivated by set learning, not a direct reproduction of the original Set Transformer. Figure~\ref{fig:architecture} shows the implemented components and the separate output stage. The model does not generate ingredient names or chemical identifiers. Those are copied from supporting source records after prediction.

Training used AdamW, weighted multitask loss, gradient clipping, and a fixed random seed. The full run completed six epochs and selected the epoch two checkpoint, where the early stopping loss reached 0.751. Training continued to reduce the training loss afterward, but did not improve the development objective. The frozen neural model occupied 3.55 MB. The full learning history is shown in the supplementary material.

\subsection{Gemma and deterministic retrieval}

The language model comparison uses the original instruction tuned Gemma 4 - 31B checkpoint with four bit NF4 inference \cite{hrp_gemma42026}. It was not trained on the project examples. It received the same source evidence task and required structured output fields as the other approaches. Its saved responses were evaluated with the common contract. The deterministic resolver uses explicit product information, label evidence, and RxNorm mappings to return the strongest supported identity and ingredient decisions. Because the benchmark references rely on the same source rules, the resolver measures internal source consistency rather than independent medical accuracy.

\subsection{Evidence verification}

Both compact models use a deterministic adapter after learned prediction. The raw pipeline already selects and copies source records. In the final guarded pipeline, the adapter checks candidate support, agreement among available ingredient sets, and whether a unique NDC or complete formulation can be justified. It can downgrade an unsupported exact identifier to insufficient information or withhold an ingredient claim when different supported formulations remain. Two supported product outputs are compared using fixed ingredient set operations.

The development selected XGBoost thresholds were 0.60 for candidate support and sufficiency and 0.75 for formulation support. The corresponding Set Transformer thresholds were 0.40, 0.50, and 0.75. These rules may prevent unjustified predictions, but they can also reject answerable requests. Raw decisions and final guarded outputs were saved separately so that the adapter's contribution can be evaluated rather than attributed to the neural network itself.

\section{Experimental Setup}
\label{sec:setup}

\subsection{Frozen comparison and measures}

The compact models used only the approved training and development examples for learning, early stopping, and calibration. The final comparison aligns predictions by case identifier and uses the same 230 cases and frozen evaluation contract. Joint accuracy credits a case only if every applicable output field is valid and correct, including ingredient identity, required identifier or formulation support, and any two product comparison. The current scorer also checks full formulation correctness wherever it is required. Incorrect or invalid responses remain in the denominator.

Additional measures cover ingredient set accuracy for 409 applicable product decisions, unique NDC accuracy for 381 decisions, full formulation accuracy for 134 decisions, and ingredient comparison accuracy for 201 cases. Abstention accuracy covers 22 reference product requests requiring insufficient information. Output validity covers all 230 cases. These denominators differ because one case may contain two products and not every field is applicable. Scores across different denominators should not be interpreted as measuring identical decisions.

\subsection{Computing conditions}

XGBoost was trained and evaluated on a Windows CPU. The hybrid Set Transformer was trained on a Google Colab T4 GPU. Gemma inference used a Runpod A100 GPU and a different generation pipeline. Runtime, parameter count, and saved artifact size are reported as descriptive measurements. They are not controlled speed comparisons because the hardware, batching, retrieval boundaries, and inference procedures differed.

\section{Results}
\label{sec:results}

\subsection{Overall and ingredient accuracy}

The Set Transformer pipeline correctly completed 193 of the 230 challenge cases, giving 83.91\% joint accuracy. Gemma completed 194 cases correctly, or 84.35\%, while XGBoost passed 183 cases, or 79.57\%. The one case difference between the hybrid pipeline and Gemma is small on this selected benchmark, but does not establish equivalence. The deterministic resolver passed all 230 source derived cases. Its reference answers use overlapping FDA and RxNorm evidence, so the perfect score is not independent clinical validation.

\begin{table*}[t]
\caption{Final source grounded challenge results. Numerators and applicable denominators are shown to avoid comparing different units of analysis as if they were identical.}
\label{tab:main}
\centering
\footnotesize
\begin{tabular}{@{}p{0.35\textwidth}lll@{}}
\toprule
Metric & XGBoost & Hybrid Set Transformer & Gemma 4 31B \\
\midrule
Joint case accuracy & 183/230 (79.57\%) & 193/230 (83.91\%) & 194/230 (84.35\%) \\
Ingredient-set accuracy & 369/409 (90.22\%) & 373/409 (91.20\%) & 400/409 (97.80\%) \\
Full formulation accuracy & 102/134 (76.12\%) & 108/134 (80.60\%) & 127/134 (94.78\%) \\
Unique NDC accuracy & 345/381 (90.55\%) & 373/381 (97.90\%) & 372/381 (97.64\%) \\
Ingredient comparison accuracy & 169/201 (84.08\%) & 168/201 (83.58\%) & 196/201 (97.51\%) \\
Correct ambiguity abstention & 22/22 (100\%) & 22/22 (100\%) & 0/22 (0\%) \\
Valid structured responses & 230/230 (100\%) & 230/230 (100\%) & 203/230 (88.26\%) \\
\bottomrule
\end{tabular}
\end{table*}

The close overall result hides differences in factual identification. Gemma recovered 400 of 409 applicable ingredient sets and 127 of 134 full formulations. The hybrid pipeline recovered 373 and 108, respectively. Gemma also answered 196 of 201 ingredient comparisons correctly, compared with 168 for the hybrid model and 169 for XGBoost. The ingredient precision of all three systems was 100\% for scored emitted ingredient identities, while recall differed. This high precision is conditional on the source-based reference and the output contract. It is not evidence that every original drug listing is clinically correct.

\subsection{Different challenge categories}

\begin{figure*}[t]
\centering
\includegraphics[width=0.90\textwidth]{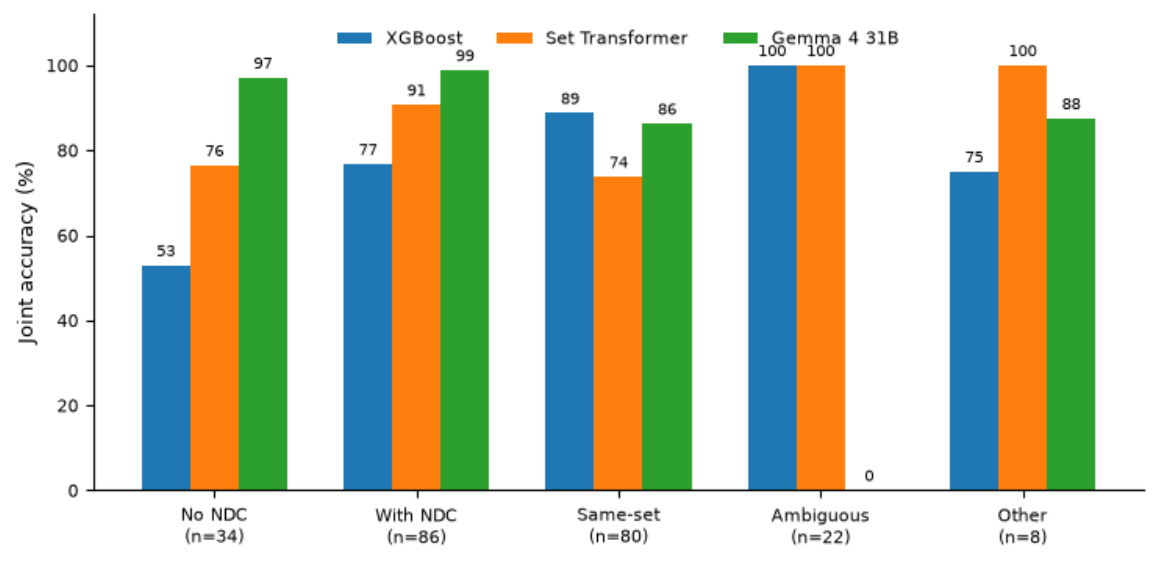}
\Description{Grouped bar chart of XGBoost, Set Transformer and Gemma joint accuracy across five challenge roles, including name conflicts, controls and ambiguity.}
\caption{Joint accuracy by challenge role. The different formulation cases without NDCs often still contain helpful formulation details or a single retrieved candidate. The ambiguity group tests a stricter name only condition.}
\label{fig:roles}
\end{figure*}

The models behaved differently when source evidence changed. Of the 34 different formulation cases without an explicit NDC, Gemma answered 33 correctly, the Set Transformer 26, and XGBoost 18. In the 86 cases with an NDC, the corresponding counts were 85, 78, and 66. In contrast, XGBoost led on the 80 same ingredient controls with 71 correct cases, compared with 69 for Gemma and 59 for the hybrid model. Figure~\ref{fig:roles} shows these results alongside the ambiguity and supplementary categories.

The identifier free category should not be confused with fully ambiguous name only queries. In most of its individual product requests the source retrieval already returned a single candidate. The selected ambiguous requests instead presented several supported but incompatible possibilities. The category analysis therefore reveals what the systems accomplish under particular evidence conditions rather than a universal ranking of their medication knowledge.

\subsection{Verification and abstention}

Evidence verification produced a substantial change in the compact pipelines. The XGBoost raw pipeline passed 188/230 cases before the final guard and 183/230 afterward. The hybrid Set Transformer improved from 172/230 (74.78\%) to 193/230 (83.91\%), a gain of 21 cases and 9.13 percentage points. Its structured output validity also increased from 184/230 before the guard to 230/230 afterward. This improvement combines better adherence to the output contract with decisions about whether source evidence justifies a specific answer.

\begin{figure*}[t]
\centering
\includegraphics[width=0.91\textwidth]{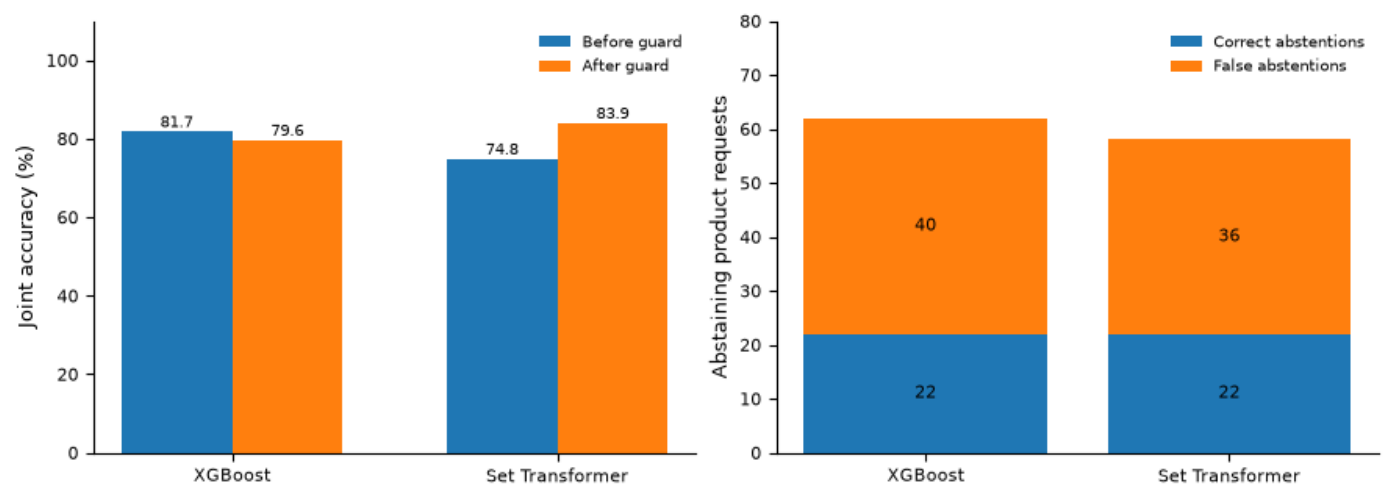}
\Description{Two panel chart showing raw and guarded joint accuracy for compact pipelines and counts of correct versus false abstentions.}
\caption{Effect of the final evidence guard on joint accuracy and abstention. Raw accuracy refers to the source copying assembler without the guard, not to unconstrained text generation. The right panel counts individual product requests that were withheld correctly or unnecessarily.}
\label{fig:guard}
\end{figure*}

All 22 designated ambiguity requests were withheld correctly by both guarded compact pipelines. But, XGBoost abstained incorrectly on 40 answerable product requests and the hybrid model on 36. The hybrid model's raw decisions had correctly abstained on only one of the designated ambiguous cases, showing that much of its final ambiguity handling was enforced by the adapter. A rule can prevent an unsupported selection but can also discard a formulation that several candidates support. The two effects are visible in Figure~\ref{fig:guard}.

Gemma failed the required abstention decision on all 22 designated ambiguous requests. This does not mean it fabricated ingredients in all 22. In 21 cases it returned multiple plausible formulations instead of the required unresolved status. In the remaining case it selected one unsupported unique product. Across the full challenge, Gemma had 27 invalid structured outputs and nine valid but incorrect outputs. Its 36 unsuccessful cases included these 22 ambiguity errors, five inconsistent output field cases, eight overly specific identification statuses, and one incorrect overlap decision. These failures involve both factual decisions and compliance with the evidence contract.

\subsection{Computational cost}

The recorded resource requirements are summarized in Table~\ref{tab:cost}. XGBoost completed training in 11.6 minutes, while the hybrid Set Transformer required approximately 20 minutes. Inference for the 230 cases took 1.76 and 3.88 seconds respectively, compared with 3.04 hours for the Gemma generation run. Different hardware and execution pipelines prevent a controlled inference speed claim. The compact saved artifacts also omit the external source catalog and deterministic adapter that support their final outputs.

\begin{table}[t]
\caption{Recorded training and inference observations. The timings were measured on different hardware and are not direct speed benchmarks.}
\label{tab:cost}
\centering
\footnotesize
\begin{tabular}{@{}p{0.40\columnwidth}lll@{}}
\toprule
Measure & XGBoost & Hybrid & Gemma \\
\midrule
Training & 11.6 min & 20.0 min & None \\
230 case inference & 1.76 s & 3.88 s & 3.04 h \\
Saved model & 10.79 MB & 3.55 MB & 31B parameters \\
Hardware & CPU & T4 GPU & A100 GPU \\
\bottomrule
\end{tabular}
\end{table}

\section{Discussion and Limitations}
\label{sec:discussion}

The overall scores were close, but the models made different kinds of errors. For RQ1, the hybrid pipeline approached Gemma's overall joint score, but the larger model was substantially better at identifying correct ingredients and formulations. For RQ2, the guarded compact pipelines handled the designated ambiguous requests correctly, although their conservative decisions also reduced the number of answerable requests they resolved. Gemma showed a different weakness. It often recognized plausible alternatives without returning the precise uncertainty status required by the task.

For RQ3, the key distinction lies between a learned model and the complete system. The Set Transformer learns representations of a request and its candidate records. The evidence adapter then decides whether an exact identifier or formulation can safely be asserted from the source. Its 9.13 point gain is an end to end system result, not evidence that a neural network alone learned the same factual capability as Gemma. The decrease observed for XGBoost also shows that stricter verification is not automatically beneficial. A useful evidence policy should prevent unsupported decisions without rejecting formulations that the available records support.

The benchmark references are derived from FDA and RxNorm records and share rules with the deterministic resolver. Source-based review was performed, but no independent clinical adjudication of every source label was completed. The challenge is also small and deliberately enriched with selected difficult cases. It comes from validation data rather than a new external cohort, and multiple cases share medication families. These facts limit the interpretation of the one case difference and of the 100\% resolver score. The 34 identifier free conflict cases are especially narrow because many already have only one retrieved candidate. The result does not establish performance on unrestricted medicine questions or on changing product listings.

The abstention results also reflect an important distribution mismatch. Only 102 approved training requests had genuine multi-formulation ingredient ambiguity, and the development partition had none of that specific type, whereas the challenge included 22. Model level uncertainty learning is therefore not fully tested. In addition, the hardware used for the three learned approaches differed. An exploratory family clustered bootstrap was performed using the frozen predictions. But, the resulting intervals do not establish statistical equivalence or generalization beyond the selected challenge.

Future work should use a new independently reviewed set of medication families, with better coverage of true ambiguity and matched answerable controls. An independent external evaluation is needed to assess whether the findings generalize beyond the present challenge. Better distinction between exact ingredient identities, salts, and broader active moieties is also needed when assessing overlap. A controlled inference study could quantify practical speed differences. An alternative evidence policy could preserve a supported shared formulation without demanding a unique NDC.

\section{Conclusion}
\label{sec:conclusion}

This study compared compact machine learning systems and an untuned large language model for source grounded OTC medicine identification. The hybrid Set Transformer achieved 83.91\% joint accuracy with 881,513 trainable parameters, close to Gemma 4 31B at 84.35\% on the selected 230 case challenge. Gemma was better at ingredient and formulation identification, while the compact pipelines obtained their stronger abstention behavior largely through deterministic verification. For the hybrid pipeline, the evidence adapter increased joint accuracy by 9.13 percentage points, although its conservative decisions also resulted in unnecessary abstention on answerable requests. Larger, independently validated evaluations are needed before these findings can be generalized.

\noindent\textbf{Code and Data Availability.}
The source code, notebooks, and aggregate results are available
in the GitHub repository.

\noindent\url{https://github.com/jibin10/otc-medication-llm-reliability}

The study uses FDA NDC, FDA Drug Labeling, and RxNorm data.
The full datasets and private evaluation records are not shared.
Users must review the applicable data usage terms and obtain
the required licenses or permissions before accessing or running
the notebooks, including an NLM/UMLS license for the full
RxNorm release.

\bibliographystyle{ACM-Reference-Format}
\bibliography{sample-base}

\appendix
\section{Supplementary Material}
\label{app:examples}

\subsection{Worked Examples and Training Diagnostics}

The following examples are drawn from archived FDA product records and saved model decisions. They show what the system received and why the final output did or did not follow the source. They are not treatment guidance, and no private benchmark records are reproduced.

\noindent\textbf{Supported identification.} A ValuMeds Allergy Relief Loratadine request supplied NDC 82725-1142. The corresponding FDA record described an oral tablet containing 10 mg loratadine. The Set Transformer identified the exact product and its supported formulation. The adapter left the output unchanged.

\noindent\textbf{Correct abstention.} The request \emph{Rapidol} contained only a product name. The retrieved records included a topical hydrocortisone 1\% cream and an oral acetaminophen 500 mg product. The raw Set Transformer selection favored the acetaminophen candidate, but the guarded output returned insufficient information because both ingredient sets were possible.

\noindent\textbf{Unnecessary abstention.} A Wal-itin comparison specified a 5 mg loratadine chewable product and a 10 mg loratadine liquid filled capsule. Two retrieved NDCs agreed on the full chewable formulation, although neither could be uniquely selected. The Set Transformer adapter withheld the chewable result rather than reporting the supported shared formulation. This is a case in which verification was too conservative.

\begin{figure}[!b]
\centering
\includegraphics[width=\columnwidth]{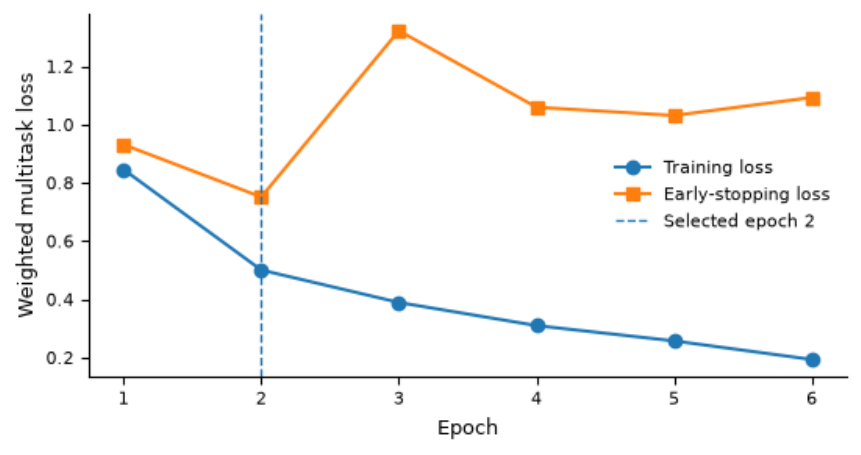}
\Description{Training and early stopping loss over six epochs for the full hybrid Set Transformer run, with the selected checkpoint at epoch two.}
\caption{Full six epoch hybrid Set Transformer training. The epoch two checkpoint minimized the early stopping loss. The figure uses the final run, not the notebook smoke test.}
\label{fig:training}
\end{figure}

\end{document}